\documentclass[runningheads]{llncs}

\usepackage{eccv}

\usepackage{eccvabbrv}
\usepackage{graphicx}
\usepackage{booktabs}
\usepackage{multirow}
\usepackage{booktabs}
\usepackage{graphicx}
\usepackage{amsmath,amssymb}
\usepackage{tabularx}
\usepackage{makecell}
\usepackage{tikz}
\usepackage{placeins}
\usetikzlibrary{arrows.meta,positioning,fit}
\usepackage[accsupp]{axessibility}

\newcommand{\internal}{Internal-\allowbreak Shoplifting}
\newcommand{\shopA}{Shoplifting2022}
\newcommand{\shopB}{Kaggle-\allowbreak Shoplifting2}

\usepackage{marvosym}

\usepackage[accsupp]{axessibility}  %

\usepackage{hyperref}

\usepackage{orcidlink}

\begin{document}

\title{Video Representation and Temporal Modeling for Shoplifting Detection in Retail Environments}
\titlerunning{Shoplifting Detection in Retail Environments}

\author{
Simone Ricci\inst{1,2}\textsuperscript{(\Letter)}
\orcidlink{0000-0001-9838-6076} \and
Niccolo Biondi\inst{3}
\orcidlink{0000-0003-1153-1651} \and
Alberto Del Bimbo\inst{1,2}
\orcidlink{0000-0002-1052-8322}
}

\authorrunning{S.~Ricci et al.}

\institute{
DINFO (Department of Information Engineering), University of Florence, Italy
\and
MICC (Media Integration and Communication Center)
\and
University of Trento, Italy\\
\textsuperscript{\Letter} \email{simone.ricci@unifi.it}
}

\maketitle

\begin{abstract}
Shoplifting is a persistent retail-security problem that causes financial losses and increases the monitoring burden on store personnel. Automatic shoplifting detection remains challenging because the relevant evidence is brief, heterogeneous, and often confined to small hand-object interactions that are partially occluded in retail CCTV footage.
This paper presents a system-level study of the representations and temporal models used for this task. We first compare a privacy-oriented, pose-only pipeline with a full-frame video pipeline that couples video foundation models with temporal anomaly scorers. We then investigate the effects of representation and temporal modeling by comparing two modern video foundation models and six scoring architectures.
We validate our study on three heterogeneous shoplifting datasets and evaluate both frame-level discrimination and video-level behavior. We observe that full-frame video representations outperform the evaluated pose baseline on a specific dataset, which may be attributed to body occlusion and pose-estimation errors. Across our experiments, different video foundation models exhibit a sensitivity-selectivity trade-off. The scorer architecture comparison shows that the downstream scoring architecture materially affects system performance. We conclude with practical implications for retail-security deployment and responsible human review.

\end{abstract}

\section{Introduction}
\label{sec:intro}
\label{sec:intro}

Retail shoplifting is a persistent security problem that causes financial losses and increases the monitoring burden on store personnel~\cite{Rashvand_2025_WACV, Rashvand_2025_CVPR,yao2026periodic_final}. Automatic detection remains challenging because shoplifting events are temporally sparse, visually heterogeneous, and highly context dependent. The decisive evidence may occupy only a short temporal interval~\cite{martinez2021criminal}, for example, when a product is moved from a shelf toward clothing, a pocket, or a bag. Similar motions may also occur during legitimate shopping, when customers inspect products, compare labels, reorganize personal belongings, or temporarily obscure an item with their body~\cite{nazir2023suspicious, Rashvand_2025_WACV}. Reliable detection, therefore, requires interpreting brief actions together with their temporal evolution and surrounding retail context.

The characteristics of retail CCTV further complicate this distinction. 
Surveillance cameras are often installed at elevated, oblique viewpoints to cover large fields of view, producing substantial scale variation and frequent self- and scene occlusion~\cite{cormier2022surveillance}. In retail environments, shelving may obscure large portions of shoppers and leave only small visible body regions, complicating person detection and tracking~\cite{niculescu2025mctr}. 
When the relevant interaction occupies a small image region, video compression and spatial downsampling can further attenuate discriminative visual detail~\cite{obyrne2022compression,bian2025tiny}. Moreover, anomalous events may be embedded within long, untrimmed recordings and occupy only a limited temporal interval, motivating explicit temporal modeling and careful control of false positives~\cite{majhi2024oectst}. A useful system must therefore preserve scene context and temporal continuity while limiting the amount of footage presented for human review~\cite{martinez2021criminal,yao2026periodic_final}.

Recent shoplifting research has increasingly considered human-pose representations because skeletal data provide a compact and privacy-oriented description of human motion~\cite{Rashvand_2025_WACV, Rashvand_2025_CVPR,yao2026periodic_final}. Pose-based approaches are attractive when appearance information should be suppressed, but their effectiveness depends on reliable keypoint estimation and tracking. In retail scenes, small person scale and occlusion by the body, shelving, products, bags, or other customers can degrade the upper-body keypoints needed to represent fine-grained hand-to-object and hand-to-body interactions. Moreover, pose representations omit object appearance and much of the surrounding scene context. Full-frame video encoders preserve access to this broader visual evidence, although spatial downsampling may weaken information contained in small image regions~\cite{bian2025tiny}. These complementary properties motivate an empirical comparison of pose-based and full-frame video pipelines for shoplifting detection.

This paper presents a system-level study of self-supervised video representations and temporal scoring models for shoplifting detection across heterogeneous retail video sources. We first compare the STG-NF pose-only pipeline~\cite{hirschorn2023stgnf} with a full-frame RGB video pipeline based on V-JEPA2 features~\cite{assran2025vjepa2} and the temporal architecture of Uncertainty-Regulated Dual Memory Units (UR-DMU)~\cite{zhou2023urdmu}. Because the pipelines differ not only in input representation but also in preprocessing, architecture, and training objective, we treat this experiment as a system-level comparison rather than a controlled pose-versus-RGB experiment.

Within the RGB video pipeline, we conduct controlled component comparisons. We compare V-JEPA2 with Recurrent Video Masked Autoencoders~\cite{zoran2026rvm} under a common temporal scorer and six scoring architectures using the same extracted video features. Our main anomaly scorer adopts the temporal architecture of Uncertainty-Regulated Dual Memory Units (UR-DMU)~\cite{zhou2023urdmu}, adapted to the dense event supervision available in our setting. Freezing the video encoders concentrates task-specific learning on the temporal scoring stage, enables a clearer comparison of the evaluated components, and preserves general-purpose pretrained representations rather than adapting the video features to the specific training data.

We evaluate the systems on 707 videos from three retail-specific sources: two public datasets and one restricted internal staged-video corpus. The internal corpus contains 183 normal and shoplifting videos with temporal event annotations and is included solely to broaden the range of evaluated recording conditions. Complementary feature-position- and video-level measures are used to examine representation sensitivity, temporal modeling, source-dependent performance, and fixed-threshold event-hit behavior.

Our contributions are as follows:
\begin{itemize}

\item We provide a system-level comparison between an adapted pose-only anomaly-detection pipeline and a full-frame RGB video pipeline under a specific dataset and the same evaluation protocol. The results must be interpreted only at the system level.

\item We decompose the RGB evaluation into controlled encoder and temporal-scorer comparisons, considering two frozen video encoders and six scoring architectures under shared experimental protocols.

\item We provide a multi-source empirical evaluation across 707 retail videos, using source-aware feature-position- and video-level reporting to characterize heterogeneous error profiles and the trade-off between missed soplifting actions and false alarms.

\end{itemize}

The evaluated systems produce temporal anomaly scores intended to prioritize video segments for trained human review; they do not infer identity, intent, or guilt.

\section{Related Work}
\label{sec:related}

\subsection{Shoplifting Detection and Retail-Security Video}

Early systems used tracking, handcrafted cues, and predefined person--object interactions. Arroyo et al. combined human tracking and expert rules~\cite{arroyo2015expert}; Martínez-Mascorro et al. used 3D convolutions for behavior preceding shoplifting~\cite{martinez2021criminal}; and Reid et al. studied interpretable social signals~\cite{reid2021social}. Later work adopted convolutional, recurrent, and tracking-derived representations~\cite{ansari2022expert,ansari2022esar,ansari2023optimized,kirichenko2022hybrid,muneer2023shoplifting,nazir2023suspicious}. Recent RGB systems address less controlled retail footage or combine appearance, motion, and pose cues~\cite{verma2025vigilis,ansari2025finegrained}.

Pose-based approaches suppress appearance information. Postural recurrent models and the PosturalNet model body configuration directly~\cite{ansari2024postural,ansari2025posturalnet}. PoseLift introduced a real-world keypoint benchmark, Shopformer specialized Transformers for pose sequences, and RetailS studied adaptation in changing multi-camera environments~\cite{Rashvand_2025_WACV, Rashvand_2025_CVPR,yao2026periodic_final}. These methods motivate privacy-oriented analysis but remain dependent on reliable upper-body detection and tracking.

\subsection{Video Anomaly Detection}

Video anomaly detection identifies temporally localized events that deviate from normal activity, often in long and weakly annotated surveillance videos. Recent methods therefore emphasize temporal representation learning and robust separation between normal and anomalous segments. RTFM improved feature-magnitude learning~\cite{tian2021rtfm}, while UR-DMU introduced normal and abnormal memories with uncertainty regulation~\cite{zhou2023urdmu}. Vision--language approaches subsequently incorporated semantic or explanatory supervision~\cite{joo2023cliptsa,wu2024vadclip,wu2024openvocabulary,zanella2024lavad,zhang2025holmes,ye2025vera}.
We study compact temporal scoring models operating on frozen video representations. Although several evaluated scorers were originally proposed for weakly supervised VAD, we use their temporal architectures with dense event labels. We report both frame-level discrimination and video-level event hits, since frame-level metrics alone may not reflect incident-level behavior~\cite{rashvand2026events}.

\subsection{Video Foundation Models}

Self-supervised video pretraining learns transferable representations of motion and interaction. VideoMAE reconstructs masked inputs, InternVideo combines complementary pretraining objectives, and CLIP provides image--text alignment~\cite{tong2022videomae,wang2022internvideo,radford2021clip}. Our comparison focuses on two recent video-native encoders: V-JEPA2 predicts masked latent states~\cite{assran2025vjepa2}, whereas RVM recurrently propagates visual state under a masked-reconstruction objective~\cite{zoran2026rvm}. We compare these representations under a common temporal scorer and evaluation protocol for shoplifting detection.

\section{Method}

\subsection{Problem Formulation}

Let a video be represented as a sequence of RGB frames $X=(x_1,\ldots,x_T)$. The video is divided into $N$ overlapping clips of length $L$, where the $t$-th clip begins at frame $r_t$. A video encoder $E$ maps each clip to a $D$-dimensional latent representation:
\begin{equation}
z_t = E\left(x_{r_t:r_t+L-1}\right),
\qquad
z_t \in \mathbb{R}^{D},
\label{eq:encoder}
\end{equation}
where $t=1,\ldots,N$. The resulting temporally ordered feature sequence is denoted by $Z=(z_1,\ldots,z_N)$.

A temporal scoring model $g_\psi$ processes the latent sequence and estimates an anomaly score for each feature position. Given a temporal context centered at position $t$, the corresponding score is
\begin{equation}
s_t =
\sigma\left(
g_\psi\left(z_{t-k:t+k}\right)
\right),
\qquad
s_t \in [0,1],
\label{eq:score}
\end{equation}
where $k$ determines the temporal context and $\sigma$ denotes the sigmoid function. Higher values of $s_t$ indicate stronger evidence of shoplifting within the temporal interval represented by $z_t$.

\begin{figure}[t]
    \centering
    \includegraphics[width=\textwidth]{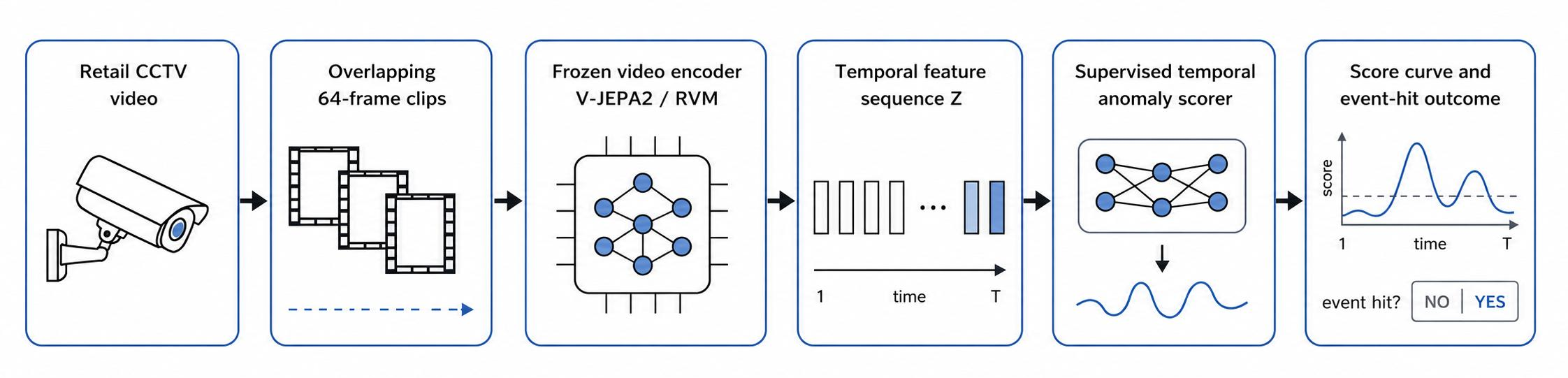}
    \caption{RGB Video system overview. A frozen video encoder converts overlapping clips into a temporal feature sequence. A densely supervised scorer produces an anomaly curve; overlapping scorer-window predictions are averaged before timestep- and video-level evaluation.}
    \label{fig:pipeline}
\end{figure}

Ground-truth event intervals are projected from frame time onto the feature-time axis, producing temporally aligned binary labels $y_t \in {0,1}$. The learning objective is to estimate a sequence of anomaly scores that distinguishes shoplifting intervals from ordinary shopping activity while preserving their temporal localization. Fig.~\ref{fig:pipeline} provides an overview of the complete system.

\subsection{Frozen Video Representations}

The video encoder used across all experiments is the \texttt{vjepa2\_vit\_large} model~\cite{assran2025vjepa2}. Each input frame is resized to $256\times256$ pixels, and the encoder processes clips of $L=64$ consecutive frames with a temporal stride of 16 frames. Consecutive clips therefore overlap by 48 frames, corresponding to a $75\%$ temporal overlap, and produce one feature vector every 16 input frames. This overlapping extraction scheme provides temporally dense representations while allowing each feature to encode a broader motion context.

For each clip, the output patch tokens are averaged to obtain a single $D$-dimensional descriptor. The resulting sequence of clip-level features preserves their temporal order and serves as input to the anomaly scorer. The encoder remains frozen throughout scorer training; consequently, only the parameters of the temporal scoring model are optimized. This design reduces the number of task-specific trainable parameters, preserves the general-purpose pretrained representation, and enables controlled comparisons among scoring architectures without simultaneously modifying the visual feature space.

For the encoder comparison, V-JEPA2 is replaced by Recurrent Video Masked Autoencoders (RVM)~\cite{zoran2026rvm}, while the downstream scorer, data partitions, temporal labels, optimization schedule, checkpoint-selection criterion, and evaluation protocol are held fixed. RVM recurrently propagates a latent visual state across time and therefore provides a complementary representation to the latent-predictive formulation of V-JEPA2. This comparison evaluates the sensitivity of the RGB pipeline to the choice of frozen video encoder under otherwise common experimental conditions.

\subsection{Supervised Temporal Scoring}
\label{sec:method}

Our principal temporal scorer adopts the global-and-local attention mechanism and dual normal and abnormal memory banks of UR-DMU~\cite{zhou2023urdmu}. We adapt these architectural components to dense event supervision, replacing the original weakly supervised learning formulation and normal-data uncertainty objective. Each extracted feature position is assigned a binary label aligned with the annotated event intervals, and binary cross-entropy provides the primary training signal.

Training sequences are divided into overlapping chunks of 16 feature vectors with a stride of four features. Sequences shorter than the required chunk length are padded, and a validity mask excludes padded positions from the loss. The same chunk length and stride are used during inference. When multiple overlapping chunks produce predictions for the same feature position, their scores are averaged, while predictions corresponding to padded positions are discarded.

The scorer is optimized using
\begin{equation}
\mathcal{L}
=
\mathcal{L}_{\mathrm{BCE}}
+
\mathcal{L}_{\mathrm{rank}}
+
\lambda_{\mathrm{sp}}\mathcal{L}_{\mathrm{sp}}
+
\lambda_{\mathrm{sm}}\mathcal{L}_{\mathrm{sm}},
\label{eq:loss}
\end{equation}
where the dense binary cross-entropy loss is
\begin{equation}
\mathcal{L}_{\mathrm{BCE}}
=
-\frac{1}{|\mathcal{V}|}
\sum_{t\in\mathcal{V}}
\left[
y_t\log s_t
+
(1-y_t)\log(1-s_t)
\right].
\end{equation}
Here, $\mathcal{V}$ denotes the set of valid, non-padded feature positions, $y_t\in{0,1}$ is the temporally aligned ground-truth label, and $s_t\in[0,1]$ is the predicted anomaly score.

We retain a chunk-level ranking term as an auxiliary regularizer:
\begin{equation}
\mathcal{L}_{\mathrm{rank}}
=
\left[
m
-
\mu_{\max}^{+}
+
\mu_{\max}^{-}
\right]_{+},
\label{eq:rank}
\end{equation}
where $\mu_{\max}^{+}$ and $\mu_{\max}^{-}$ are the mean maximum valid scores over positive and normal chunks in the batch, respectively, and $[a]_{+}=\max(a,0)$. A chunk is considered positive when it contains at least one anomalous feature position. The ranking term is evaluated only for batches containing both positive and normal chunks, using a margin of $m=1$. Unlike weakly supervised multiple-instance learning, this term is not the primary source of anomaly supervision; it instead encourages separation between densely labeled positive and normal sequences.
The sparsity and temporal-smoothness regularizers are defined as
\begin{equation}
\mathcal{L}_{\mathrm{sp}}
=
\frac{1}{|\mathcal{V}|}
\sum_{t\in\mathcal{V}} s_t,
\end{equation}
and
\begin{equation}
\mathcal{L}_{\mathrm{sm}}
=
\frac{1}{|\mathcal{P}|}
\sum_{(t-1,t)\in\mathcal{P}}
\left(s_t-s_{t-1}\right)^2,
\end{equation}
where $\mathcal{P}$ denotes the set of adjacent valid feature positions.

\section{Experimental Evaluation}
\label{sec:experiments}

\subsection{Data Sources and Provenance}

We evaluate three retail-specific video sources comprising 707 videos: two publicly available datasets and one restricted internal staged-video corpus. The internal dataset is included as an additional experimental source to broaden the range of recording conditions considered in the study.

\paragraph{\internal{}.}
\internal{} is a restricted internal corpus containing 183 staged videos recorded in controlled environments configured as retail aisles and product-display areas. It contains variations in camera viewpoint, participant appearance, clothing, product category, the presence of shopping carts and bags, and single- and multi-person activity. The recordings include ordinary shopping behavior and staged concealment events under different levels of occlusion and scene complexity.

The predefined partition contains 130 training videos, comprising 48 normal and 82 shoplifting examples, and 53 test videos, comprising 21 normal and 32 shoplifting examples. During anonymous review, the source is referred to as \internal{} to avoid identifying the collecting institution. It is used only as one of the three experimental sources evaluated in this study and is not presented as a dataset or benchmark contribution.

\paragraph{\shopB{}.}
It corresponds to the Kaggle collection ``shoplifting dataset 2.0 (4 labels),'' uploaded by Mohamed Hisham~\cite{hishamShoplifting20}. We use the complete collection of 342 videos and map its four original categories to the binary normal/shoplifting formulation adopted in this study. This produces 233 normal and 109 shoplifting videos, with no exclusions. A class-stratified 80/20 partition yields 273 training and 69 test videos.

\paragraph{\shopA{}.}
\shopA{} is the synthetic Shoplifting Dataset (2022) introduced by Ansari and Singh~\cite{ansari2023shopliftingdataset}. The original release contains 182 videos depicting normal shopping and product-concealment behavior. We establish a partition of 126 training videos and 56 test videos.

\subsection{Temporal Annotations}

All scorers are trained using temporally aligned event annotations. The \internal{} corpus includes onset and offset times for each staged concealment event. For \shopA{} and \shopB{}, the available video-level labels are extended with temporal event annotation for this study.
Event onset is defined as the beginning of sustained product movement toward a concealment location, such as clothing, a pocket, or a bag, following ordinary pickup or inspection. Event offset marks the end of the corresponding concealment-directed manipulation. Product inspection, comparison, replacement, and empty-handed movement toward clothing or personal belongings are not labeled anomalous in isolation. Multiple intervals are permitted when a video contains distinct concealment episodes.
Table~\ref{tab:data} summarizes the dataset partitions and the distribution of positive labels over aligned feature positions.

\begin{table}[t]
\centering
\caption{Composition of the evaluation corpus. N/S denotes normal/shoplifting videos. Positive-position counts are computed over the temporally aligned feature sequences used by the RGB scorers.}
\label{tab:data}
\resizebox{\linewidth}{!}{%
\begin{tabular}{lrrrrrr}
\toprule
Dataset
& Train N/S
& Train videos
& Test N/S
& Test videos
& Train positive/total
& Test positive/total \\
\midrule
\internal{}
& 48/82
& 130
& 21/32
& 53
& 893/7,159 (12.5\%)
& 312/1,846 (16.9\%) \\
\shopB{}
& 186/87
& 273
& 47/22
& 69
& 577/6,163 (9.4\%)
& 145/1,626 (8.9\%) \\
\shopA{}
& 62/64
& 126
& 28/28
& 56
& 705/2,794 (25.2\%)
& 212/1,244 (17.0\%) \\
\midrule
Total
& 296/233
& 529
& 96/82
& 178
& 2,175/16,116 (13.5\%)
& 669/4,716 (14.2\%) \\
\bottomrule
\end{tabular}%
}
\end{table}

\begin{table}[t]
\centering
\caption{Temporal and recording characteristics of the three datasets. Video and event durations are reported as mean/median/maximum in seconds. Coverage denotes the union duration of annotated events relative to the total video duration and to the duration of shoplifting videos, respectively.}
\label{tab:data_stats}
\scriptsize
\setlength{\tabcolsep}{3.5pt}
\resizebox{\textwidth}{!}{%
\begin{tabular}{lcrrcccc}
\toprule
Dataset &
Total duration &
Videos &
Video duration &
Events &
Event duration &
Coverage (\%) &
Dominant resolution \\
\midrule
\internal{} &
01:17:46 &
183 &
25.50/16.37/370.61 &
140 &
4.48/4.00/14.00 &
13.44/25.04 &
$1920\times1080$ \\
\shopB{} &
01:18:06 &
342 &
13.70/14.00/26.00 &
109 &
4.17/4.03/8.77 &
9.70/30.29 &
$704\times576$ \\
\shopA{} &
00:33:43 &
182 &
11.12/10.93/20.67 &
106 &
4.41/3.50/10.50 &
23.10/46.38 &
$640\times480$\\
\bottomrule
\end{tabular}}
\end{table}

The statistics in Table~\ref{tab:data_stats} highlight the complementary properties of the three sources. The \internal{} dataset combines diverse camera viewpoints, product interactions, and multi-person scenes with a substantially broader range of video durations than the two public datasets. Its longest recording exceeds six minutes, whereas the public datasets predominantly contain short clips. It therefore provides a more demanding setting in which brief shoplifting evidence may occur within extended ordinary activity.

Mean event duration is similar across datasets, ranging from 4.17 to 4.48 seconds. Events occupy 9.70\% of the total duration of \shopB{} and 23.10\% of \shopA{}. Within shoplifting videos, temporal coverage ranges from 25.04\% for \internal{} to 46.38\% for \shopA{}. The datasets also differ in the relative temporal placement of events: the 70.6\% of \shopB{} event onsets occur between normalized positions 0.3 and 0.5, compared with 32.9\% for \internal{} and 28.3\% for \shopA{}.

\subsection{Metrics and Decision Rule}

We report ROC-AUC and PR-AUC over the aligned temporal feature
positions as the primary evaluation measures, following prior
human-centric and shoplifting-oriented anomaly detection
evaluations~\cite{Noghre_2024_WACV,Rashvand_2025_WACV,
Rashvand_2025_CVPR}. Both metrics summarize discrimination
over a range of decision thresholds rather than at a single
operating point~\cite{fawcett2006roc,davis2006relationship}.
PR-AUC is additionally emphasized because it is particularly
informative when anomalous positions constitute the minority
class~\cite{saito2015precision}.

F1 score and balanced accuracy are reported as secondary
descriptive measures at the fixed threshold $\tau=0.5$.
Because no separate calibration or threshold-selection set is
used, these threshold-dependent results are not interpreted as
deployment-optimal operating points or as measures of score
calibration. Equal error rate (EER), defined by the operating
point at which the false-positive and false-negative rates are
equal, is additionally reported for STG-NF
comparison~\cite{Noghre_2024_WACV,Rashvand_2025_WACV,
Rashvand_2025_CVPR}.

Temporal metrics are computed from the aggregated score
sequence obtained by averaging predictions at positions shared
by overlapping scorer windows. At video level, a shoplifting video is counted as a true positive
when at least one score exceeding $\tau=0.5$ occurs within an
annotated event interval; otherwise, it is counted as a false
negative. A normal video is counted as a false positive when any
temporal score exceeds the threshold and as a true negative
otherwise. We report TP, FP, FN, TN, miss rate,
\begin{equation}
\mathrm{Miss\ Rate}
=
\frac{\mathrm{FN}}
{\mathrm{TP}+\mathrm{FN}},
\end{equation}
and false-positive rate,
\begin{equation}
\mathrm{FPR}
=
\frac{\mathrm{FP}}
{\mathrm{FP}+\mathrm{TN}}.
\end{equation}

This event-hit criterion measures whether the system raises an
alarm during an annotated event. It does not measure boundary
accuracy, temporal coverage, alarm duration, fragmentation, or
detection latency.

\subsection{Implementation Details}
\label{sec:impl}

\paragraph{Pose-only system.}
We evaluate a pose-only reference system based on the public STG-NF implementation~\cite{hirschorn2023stgnf}. Its spatio-temporal pose-graph representation, normalizing-flow model, and native anomaly-detection objective are retained. For preprocessing, person keypoints are extracted using YOLO11x-pose, associated across frames to form trajectories, linearly interpolated across missing observations, and temporally smoothed before STG-NF inference.

\paragraph{Position-wise scorers.}
The \emph{linear} baseline applies a shared affine classifier independently to each feature position. It therefore measures the discriminative information available in individual frozen descriptors without explicit temporal modeling.
The \emph{MLP} baseline applies input layer normalization followed by two fully connected layers with 256 hidden units, GELU activations, and dropout. A final linear projection and sigmoid produce the anomaly probability. This baseline increases nonlinear classification capacity while remaining position-wise.

\paragraph{Recurrent scorers.}
The \emph{LSTM} scorer applies layer normalization to the input sequence and processes it using a two-layer, unidirectional LSTM with 256 hidden units~\cite{hochreiter1997lstm}. A layer-normalized linear readout maps each recurrent hidden state to an anomaly probability. Unlike the position-wise baselines, this model conditions each prediction on the preceding feature sequence.

The \emph{LSTM-memory} scorer augments the same recurrent backbone with separate learnable normal and abnormal memory banks, following the dual-memory motivation of UR-DMU~\cite{zhou2023urdmu}. Each bank contains 60 prototype vectors. LSTM states query both banks through scaled dot-product similarities, producing normal and abnormal memory reconstructions. Their combined context is projected and modulated by a learned sigmoid gate before being concatenated with the recurrent state for classification. This architecture evaluates whether explicit normal and abnormal prototypes provide complementary information beyond recurrent context alone.

\paragraph{RVM-inspired gated Transformer.}
We additionally implement a gated recurrent Transformer inspired by the recurrent state propagation of RVM~\cite{zoran2026rvm}. Input descriptors are layer normalized and projected to 256 dimensions. The model then maintains a latent state that is updated sequentially across the $M$ feature positions. At each position, GRU-style update and reset gates control the interaction between the current descriptor and the preceding state. The candidate state is computed by two Transformer integration blocks, each containing four-head attention, cross-attention to the reset-gated recurrent state, and a feed-forward layer with expansion ratio four~\cite{vaswani2017attention}. A learned-query cross-attention readout maps the resulting state at each position to an anomaly probability. This is a task-specific temporal scorer inspired by RVM rather than the RVM video encoder itself.

\paragraph{Shared optimization protocol.}
Unless otherwise specified, the scorer hidden dimension is set to 256, with two processing layers and a dropout rate of $0.1$. All architectures operate on temporal chunks of $M=16$ feature positions with a stride of four, as defined in Sec.~\ref{sec:method}, and are optimized using the common objective in Eq.~\ref{eq:loss}. The loss weights are fixed to $\lambda_{\mathrm{sp}}=\lambda_{\mathrm{sm}}=8\times10^{-5}$ for every configuration.

Models are trained for 20 epochs using AdamW~\cite{loshchilov2019adamw}, with an initial learning rate of $10^{-4}$, weight decay of $10^{-4}$, and cosine annealing to a minimum learning rate of $10^{-6}$. Each optimizer step uses 256 temporal chunks. The frozen video features, temporal labels, train--test partitions, augmentation settings, loss formulation, and optimization hyperparameters are held fixed across scorer architectures. No architecture-specific hyperparameter tuning is performed.

\paragraph{Training augmentation.}
Horizontal flipping is applied in video space before feature extraction, and the resulting representation is included as an additional training sequence with unchanged temporal labels. Feature-space perturbations are then applied online during scorer training. With probability $0.20$, a contiguous span covering $15\%$ of a temporal chunk is masked, corresponding to two feature positions for $M=16$. Feature channels are independently dropped with probability $0.05$ using a mask shared across temporal positions, and zero-mean Gaussian noise with standard deviation $0.01$ is added to the input features.

\paragraph{Inference and reproducibility.}
At inference, overlapping chunks may produce multiple scores for the same feature position; these predictions are averaged. Threshold-free ROC-AUC and PR-AUC constitute the primary evaluation measures, while threshold-dependent results use the same uncalibrated threshold $\tau=0.5$ across architectures and datasets. Training is performed on a single NVIDIA A100 GPU, and the final-epoch checkpoint is used for the reported comparisons.

\subsection{Pose and RGB Video System Comparison}

Table~\ref{tab:pose} compares the STG-NF pipeline with the V-JEPA2--temporal-scorer pipeline on the \shopA{} dataset. Both use the same train/test split and evaluation metrics.
The video system obtains higher point estimates: AUC-ROC increases from 0.509 to 0.849, AUC-PR from 0.161 to 0.488, and EER decreases from 0.486 to 0.252. Qualitative inspection of the STG-NF inputs suggests three recurring sources of error: unstable wrist and elbow estimates at small person scale, occlusion by the torso, bags, shelves, or other people, and interpolated trajectories that are geometrically smooth but behaviorally implausible. The video system retains scene and object evidence that is absent from skeleton coordinates. The result therefore indicates that this pose-anomaly configuration is poorly matched to the evaluated low-detail footage; it does not imply that pose-based shoplifting detection is generally inferior. PoseLift and Shopformer demonstrate that pose sequences can remain effective when keypoint extraction and tracking are sufficiently reliable~\cite{Rashvand_2025_WACV, Rashvand_2025_CVPR}.

\begin{table}[t]
\centering
\caption{System-level comparison on \shopA{}. The systems share the dataset split and evaluation metrics.}
\label{tab:pose}
\begin{tabular}{lccc}
\toprule
System & AUC-ROC $\uparrow$ & AUC-PR $\uparrow$ & EER $\downarrow$ \\
\midrule
STG-NF pose pipeline & 0.509 & 0.161 & 0.486 \\
V-JEPA2 + supervised temporal scorer & \textbf{0.849} & \textbf{0.488} & \textbf{0.252} \\
\bottomrule
\end{tabular}
\end{table}

\subsection{Multi-Dataset Reference Results}

Table~\ref{tab:mainresults} reports the performance of the video pipeline on held-out videos from the three data sources. No video-level or feature-level augmentation is used in this experiment. On the pooled test set, the model achieves an AUC-ROC of 0.874 and an AUC-PR of 0.583. At the fixed threshold $\tau=0.5$, the event-hit evaluation identifies 69 of the 82 shoplifting videos and correctly rejects 87 of the 96 normal videos, corresponding to a miss rate of 15.9\% and a false-positive rate of 9.4\%.

\begin{table}[t]
\centering
\caption{Reference multi-dataset results. ROC-AUC, PR-AUC, F1, and
balanced accuracy are computed over aligned feature positions. TP, FP, FN,
TN, miss rate, and FPR are computed at the video level. Pooled AUC values
are reported in the text.}
\label{tab:mainresults}
\resizebox{\textwidth}{!}{%
\begin{tabular}{lccccrrrrc}
\toprule
Dataset / aggregation & AUC-ROC & AUC-PR & F1 & Bal. Acc. & TP & FP & FN & TN & Miss/FPR (\%) \\
\midrule
\internal & 0.832 & 0.582 & 0.566 & 0.721 & 23 & 3 & 9 & 18 & 28.1/14.3 \\
\shopB & 0.987 & 0.831 & 0.808 & 0.897 & 22 & 0 & 0 & 47 & 0.0/0.0 \\
\shopA & 0.858 & 0.527 & 0.612 & 0.787 & 24 & 6 & 4 & 22 & 14.3/21.4 \\
\bottomrule
\end{tabular}}
\end{table}

The per-dataset results reveal differences that are not fully represented by the pooled metrics. On \shopB{}, no video-level errors are observed on the evaluated split.

The \internal{} dataset has the highest miss rate, with 9 of 32 shoplifting videos undetected. Its AUC-PR of 0.582 remains close to the pooled value, indicating that the model preserves useful ranking performance but assigns insufficient scores to some positive events. This may reflect greater variation in event appearance, weaker visual evidence, or stronger similarity between shoplifting and routine customer behaviour.

By contrast, \shopA{} has a lower miss rate but the highest false-positive rate, with 6 of 28 normal videos incorrectly flagged. This suggests that some normal activities in this domain resemble the visual or temporal patterns associated with shoplifting. Differences in viewpoint, scene layout, and customer--object interactions may contribute to these false alarms, yielding higher sensitivity at the cost of reduced specificity.

Overall, the three datasets exhibit different error profiles. \internal{} is primarily affected by missed positive events, whereas \shopA{} is more affected by false alarms, and \shopB{} shows strong performance on the evaluated split. These differences motivate the use of per-domain reporting alongside pooled results and indicate that model performance depends partly on the visual and temporal characteristics of each data source.

\subsection{Encoder Comparison}

We compare RVM and V-JEPA2 while using the same supervised UR-DMU scorer. Both video-level and feature-level augmentations described in Sec.~\ref{sec:impl} are applied. All configurations use the same data partitions, dense annotations, loss function, scorer architecture, augmentation protocol, checkpoint-selection rule, and event-hit evaluation for fairness.

V-JEPA2 achieves higher pooled AUC-ROC and AUC-PR values and produces four fewer false-positive videos at the fixed threshold. Conversely, RVM detects four additional shoplifting videos. The two encoders therefore exhibit different sensitivity--specificity trade-offs under the evaluated setting. Because the comparison is based on a single run, score calibration may differ across encoders, and uncertainty estimates are unavailable; these results do not establish statistical superiority. In a deployment setting, encoder and threshold selection would require validation on the target domain and an explicit cost model accounting for missed incidents and false alarms.

\begin{table}[t]
\centering
\caption{Encoder comparison using the same supervised UR-DMU scorer and augmented evaluation protocol. AUC values are pooled over concatenated aligned test positions, while confusion counts are computed at the video level.}
\label{tab:encoders}
\resizebox{\textwidth}{!}{%
\begin{tabular}{lccccrrrrc}
\toprule
Encoder & AUC-ROC & AUC-PR & F1 & Bal. Acc. & TP & FP & FN & TN & Miss/FPR (\%) \\
\midrule
RVM & 0.892 & 0.639 & 0.644 & 0.810 & \textbf{70} & 12 & \textbf{12} & 84 & \textbf{14.6}/12.5 \\
V-JEPA2 & \textbf{0.909} & \textbf{0.687} & \textbf{0.657} & \textbf{0.822} & 66 & \textbf{8} & 16 & \textbf{88} & 19.5/\textbf{8.3} \\
\bottomrule
\end{tabular}}
\end{table}

\subsection{Temporal Scorer Ablation}

Table~\ref{tab:scorers} compares six different temporal scorers using the same frozen V-JEPA2 as feature extractor.

\begin{table}[t]
\centering
\caption{Temporal scorer comparison using the same frozen V-JEPA2 as feature extractor. AUC values are pooled over concatenated aligned test positions, while confusion counts are computed at the video level.}
\label{tab:scorers}
\resizebox{\textwidth}{!}{%
\begin{tabular}{lccccrrrrc}
\toprule
Scorer & AUC-ROC & AUC-PR & F1 & Bal. Acc. & TP & FP & FN & TN & Miss/FPR (\%) \\
\midrule
UR-DMU & \textbf{0.909} & \textbf{0.687} & \textbf{0.657} & \textbf{0.822} & 66 & \textbf{8} & 16 & \textbf{88} & 19.5/\textbf{8.3} \\
LSTM & 0.892 & 0.618 & 0.587 & 0.764 & 63 & 14 & 19 & 82 & 23.2/14.6 \\
LSTM + memory & 0.898 & 0.652 & 0.615 & 0.773 & 64 & 11 & 18 & 85 & 22.0/11.5 \\
RVM-gated Transformer & 0.886 & 0.549 & 0.575 & 0.753 & \textbf{68} & 16 & \textbf{14} & 80 & \textbf{17.1}/16.7 \\
MLP & 0.897 & 0.591 & 0.604 & 0.767 & 66 & 15 & 16 & 81 & 19.5/15.6 \\
Linear & 0.845 & 0.431 & 0.266 & 0.584 & 38 & 14 & 44 & 82 & 53.7/14.6 \\
\bottomrule
\end{tabular}}
\end{table}

UR-DMU achieves the highest observed AUC-ROC, AUC-PR, F1 score, and balanced accuracy, while also producing the lowest video-level false-positive rate. The RVM-gated Transformer detects two additional positive videos, but its false-positive rate is approximately twice that of UR-DMU. Adding memory to the LSTM improves all reported temporal metrics and reduces the number of false positives relative to the plain LSTM. By contrast, the linear scorer misses 53.7\% of positive videos.

These results support three bounded observations. First, the substantially
weaker linear baseline indicates that a single affine decision function is
insufficient under the shared representation and protocol. However, the
competitive performance of the position-wise MLP means that this comparison
does not isolate the contribution of temporal context from that of nonlinear
model capacity. Second, augmenting the LSTM with explicit memory improves
all reported metrics relative to the plain LSTM. Third, greater event-level
sensitivity can be accompanied by more false alarms, as illustrated by the
RVM-gated Transformer.

\section{Discussion and Limitations}
\label{sec:discussion}

\paragraph{Computational scope.}
The experiments were conducted offline on a single NVIDIA A100 GPU. We did not measure end-to-end latency, streaming throughput, peak memory consumption, or energy use; consequently, no claim is made regarding real-time operation, edge deployment, or energy efficiency.

\paragraph{Data availability.}
The two public datasets used in the study are available from their respective sources. The internal staged-video corpus is restricted to internal research use and is not publicly available. It is included solely as an additional experimental source and is not presented as a dataset or benchmark contribution. Any future distribution would require appropriate institutional guidance and authorization consistent with the participants' agreement.

\paragraph{Ethics and consent.}
The recordings depict staged activities performed by adult volunteers who were informed that the videos would be used for research and who explicitly agreed to being recorded and to the research use of the recordings. The dataset remains restricted to internal research use while institutional guidance and any additional authorization required for distribution are being obtained.

\section{Conclusion}
\label{sec:conclusion}

We evaluated RGB video representations and temporal scoring models for
shoplifting detection across three retail-video sources. Under the
evaluated protocols, two different video encoders, V-JEPA2 and RVM, exhibited different rankings and error profiles. UR-DMU obtained the strongest observed
ranking metrics and the lowest false-positive rate among
the six scorers. The STG-NF pose system yielded lower
point estimates on the \shopA{} dataset with respect to the RGB video system; this result is interpreted only as a system-level comparison on the specific dataset.

Our results demonstrate that pooled metrics alone can obscure substantial source-dependent differences in system behavior. Across the evaluated splits, \internal{} exhibited the highest miss rate, \shopA{} the highest false-positive rate, and \shopB{} the strongest overall point estimates. These contrasting error profiles show that performance is shaped not only by the model configuration but also by the visual, temporal, and recording characteristics of each retail source. The study therefore provides comparative baselines for shoplifting detection and highlights the importance of source-specific evaluation, explicit operating-point calibration, and actor-, camera-, and session-disjoint partitioning.

\section*{Acknowledgements}
This work was carried out within the framework of the PIA--ThermoNET project, coordinated by RECO 3.26 Srl. Part of the project activities was subcontracted to SER\&Practices Srl, Italy, which provided financial support for this research.

\bibliographystyle{splncs04}
\bibliography{main}

\end{document}